\documentclass[journal]{IEEEtran}
\usepackage{xcolor}
\usepackage[T1]{fontenc}
\usepackage{graphicx}
\usepackage{amsmath,amssymb}
\usepackage{booktabs,multirow}
\usepackage{stfloats}
\usepackage{capt-of}
\usepackage{cite}
\usepackage{etoolbox}
\usepackage[hidelinks]{hyperref}
\newcommand{\pstars}[1]{\rlap{\ensuremath{{}^{#1}}}}
\begin{document}
\title{CASAGE: Cell-Adaptive Spatial Aggregation for Single-Cell Gene Expression Prediction from Histology}
\author{Lanfeng~Zhong, Xiangyu~Sun, Lantian~Zhang, Guixuan~Xu,
Rongzhao~Zhang, Jie~Xu, Shaoting~Zhang, and Guotai~Wang
\thanks{This work was supported by the Natural Science Foundation of Sichuan Province under grant 2025ZNSFSC0455.}
\thanks{Corresponding author: Guotai Wang (guotai.wang@uestc.edu.cn).}
\thanks{Lanfeng Zhong and Guotai Wang are with the School of Mechanical and Electrical Engineering, University of Electronic Science and Technology of China, Chengdu 611731, China, and also with Shanghai Artificial Intelligence Laboratory, Shanghai 200232, China.}
\thanks{Xiangyu Sun, Lantian Zhang, Rongzhao Zhang, Jie Xu, and Shaoting Zhang are with Shanghai Artificial Intelligence Laboratory, Shanghai 200232, China.}
\thanks{Guixuan Xu is with the Department of Pathology, Sichuan Provincial People's Hospital, University of Electronic Science and Technology of China, Chengdu 610072, China.}
}
\maketitle
\begin{abstract}
Predicting single-cell gene expression from H\&E-stained histological images offers a way to study cellular heterogeneity within its spatial tissue context. Existing methods often extract cell features using predefined sampling locations or cell-centered crops, which may not fully capture variations in cell morphology and surrounding tissue context. Moreover, conventional pointwise regression supervises individual expression values but does not explicitly preserve relative expression differences among cells within the same tissue region. To address these limitations, we propose \textbf{C}ell-\textbf{A}daptive \textbf{S}patial \textbf{A}ggregation for \textbf{G}ene \textbf{E}xpression prediction (CASAGE). It learns cell-specific sampling locations and aggregation weights to select and combine relevant morphological features. A Relative Expression Preservation (REP) loss explicitly supervises within-tile expression differences. Global Expression Supervision (GES) complements cell-level supervision for single-cell prediction by modeling each gene's prevalence within a tile and its mean expression among expressing cells and across all cells. We train CASAGE on 5.86 million cells in H\&E images with Xenium measurements and evaluate it on approximately three million cells from testing images across 12 organs. Compared with the state-of-the-art model CELLO, CASAGE achieves relative improvements of 19.33\% and 32.72\% in mean gene-wise Pearson correlation in the in-distribution and out-of-distribution settings, respectively. Code is available at \url{https://github.com/lanfz2000/CASAGE}.
\end{abstract}

\section{Introduction}

Hematoxylin and Eosin (H\&E)-stained histology reveals cellular morphology and tissue organization and is widely used in pathological assessment~\cite{srinidhi2021survey}. Spatial Transcriptomics (ST) complements this morphological information by mapping gene expression to locations within tissue sections~\cite{stahl2016spatial}. However, the cost and technical demands of ST limit its routine use~\cite{ruiz2025spared}. Predicting gene expression directly from H\&E images offers a way to study spatial molecular variation without additional molecular measurements at inference~\cite{xiao2024tcgn,zhang2026diffbulk}.

Many approaches predict gene expression at individual capture spots using local histology~\cite{xiao2024tcgn}, spatial relationships among spots~\cite{zeng2022hist2st}, or alignment between image and expression features~\cite{xie2023bleep}. A spot can contain several cells, so its expression profile may conceal differences between neighboring cells. Paired H\&E images and Xenium measurements provide expression profiles at individual cell locations, enabling direct supervision of single-cell predictions~\cite{jaume2024hest,gao2026cello}.

Pathology foundation models learn transferable representations of tissue morphology through large-scale pretraining on histology images. These models are typically designed to extract patch-level features, as in UNI~\cite{chen2024uni} and Virchow2~\cite{zimmermann2024virchow2}, or to learn slide-level representations from the spatial arrangement of patches~\cite{wu2025pama}. For single-cell gene expression prediction, DeepSpot2Cell uses a pretrained pathology encoder to represent cell-centered crops~\cite{nonchev2025deepspot2cell}, GHIST uses segmentation masks to define cell regions~\cite{fu2025ghist}, and CELLO samples features from a pretrained pathology encoder at cell coordinates~\cite{gao2026cello}. Two key challenges remain. First, fixed sampling strategies may not fully capture variations in cell morphology and surrounding tissue context, limiting their ability to extract relevant local features for each cell. Second, gene expression can vary widely even among nearby cells. Minimizing prediction errors for individual cells can still leave these local differences poorly resolved. Regional averages can also conceal this variation. For example, high expression in a few cells and low expression in many cells can yield the same mean.

To address these challenges, we propose {C}ell-{A}daptive {S}patial {A}ggregation for {G}ene {E}xpression prediction (CASAGE). Given an H\&E tile and cell coordinates, the Cell-adaptive Spatial Aggregation (CSA) module builds a local morphological representation for each cell. Relative Expression Preservation (REP) helps recover expression differences among cells within the same tile, while Global Expression Supervision (GES) helps to distinguish tile-level expression patterns that share a similar average. CASAGE predicts the expression profiles of all cells within a tile in a single forward pass. Encoding each tile once avoids the per-cell encoder passes used by crop-based methods such as DeepSpot2Cell~\cite{nonchev2025deepspot2cell}. CSA learns continuous sampling locations for each cell, whereas CELLO assigns attention weights to fixed image tokens~\cite{gao2026cello}.

Our main contributions are summarized as follows.

\begin{enumerate}
\setlength{\itemsep}{1pt}
\setlength{\parskip}{0pt}
\item We present CASAGE, a framework that adapts a pretrained pathology encoder for single-cell gene expression prediction using cell- and tile-level supervision from paired H\&E and Xenium data.
\item We introduce CSA, which jointly learns cell-specific sampling locations and aggregation weights to extract relevant cell-adaptive morphological features.
\item We develop two complementary objectives for single-cell expression prediction. REP helps to resolve expression differences among cells within a tile, while GES captures tile-level expression patterns that regional averages can obscure.
\end{enumerate}

We trained CASAGE on 5.86 million cells from 36 WSIs paired with Xenium measurements. On 12 held-out WSIs containing approximately three million cells across 12 organs, CASAGE outperformed all eight existing methods in both In-Distribution (ID) and Out-of-Distribution (OOD) settings.
\section{Related Work}

\subsection{Pathology Foundation Models}

Self-supervised learning in histopathology exploits features such as the relationship between hematoxylin and eosin stains~\cite{yang2022csco} and the morphology and spatial distribution of nuclei~\cite{song2024nucleus}. Large-scale pretraining enables UNI~\cite{chen2024uni} and Virchow2~\cite{zimmermann2024virchow2} to extract patch features across diverse tissue types. At the slide level, Wu et al.~\cite{wu2025pama} incorporate patch positions into masked autoencoding to capture tissue organization. HiAdapter~\cite{liu2026hiadapter} adapts pretrained encoders to downstream tasks by accounting for stain variation and tissue morphology.

Spatial transcriptomic measurements can also guide visual representation learning. SPADE~\cite{redekop2026spade} learns from paired histology patches and gene expression profiles, while RankByGene~\cite{huang2026rankbygene} encourages similar rankings of samples in the image and gene expression spaces. Even with molecular supervision, a patch embedding can combine features from several cells, making it difficult to distinguish individual cells~\cite{gao2026cello}.

\begin{figure*}[!t]
\centering
\includegraphics[width=\textwidth,page=1,pagebox=cropbox]{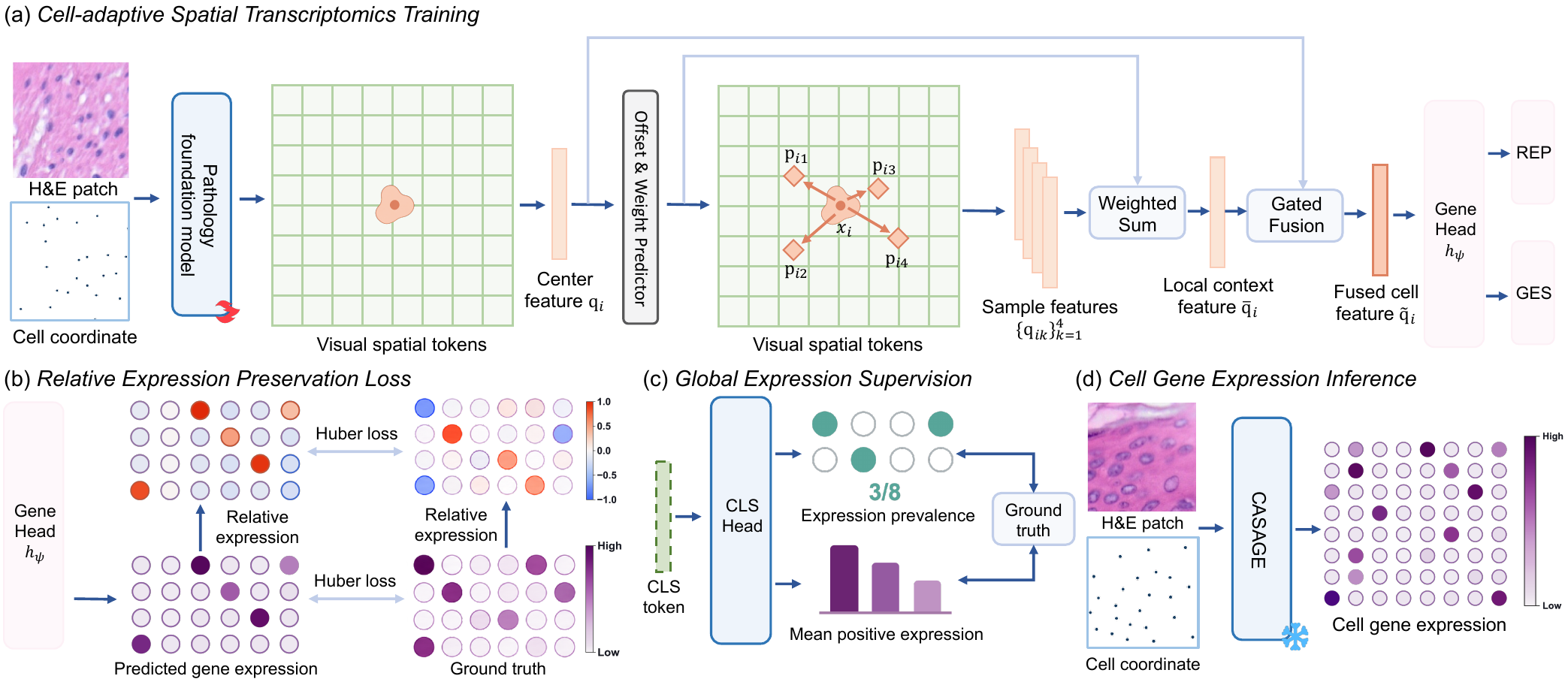}
\caption{Overview of CASAGE. (a) CSA builds the cell features used to predict expression from an H\&E tile. (b) REP supervises the resulting profiles to preserve expression differences among cells within the tile. (c) GES complements this cell-level supervision with tile-wide expression patterns. (d) Once trained, CASAGE predicts all cell profiles in one forward pass from an H\&E tile and cell coordinates.}
\label{fig:overview}
\end{figure*}

\subsection{Spatial Transcriptomics Prediction From H\&E Images}

Methods for spot-level prediction differ in how much tissue context they use. TCGN~\cite{xiao2024tcgn} predicts expression from a single spot image, while Hist2ST~\cite{zeng2022hist2st} and STAG~\cite{qu2026stag} model relationships among spots using graphs and hypergraphs, respectively. THItoGene~\cite{jia2024thitogene} uses dynamic convolution and capsule networks to extract local features, and TRIPLEX~\cite{chung2024triplex} integrates features across multiple resolutions. Other methods retrieve similar examples~\cite{yang2023egn} or align histology and expression profiles through contrastive learning~\cite{xie2023bleep,liu2026crossmodal}. These approaches predict a single profile for each spot, which can contain multiple cells.

To resolve expression within spots, scstGCN~\cite{xue2025gcn} combines measured spot profiles, spatial coordinates, and histological features in a graph, which requires molecular measurements from the target tissue at inference. Other methods predict single-cell expression directly from H\&E images. DeepSpot2Cell~\cite{nonchev2025deepspot2cell} and sCellST~\cite{chadoutaud2026scellst} investigate cell-level prediction using spot-level supervision, while GHIST~\cite{fu2025ghist} incorporates cellular structure into a multitask framework. CELLO~\cite{gao2026cello} samples image features at cell coordinates and refines them with distance-decay cross-attention to predict gene expression for each cell.

Although these predictions incorporate spatial context, CELLO's pointwise regression loss evaluates each cell independently, leaving expression differences between neighboring cells implicit. Its auxiliary loss uses the sum of expression values for each gene within a tile, obscuring the separate contributions of expression prevalence and intensity. CASAGE addresses these limitations by adapting feature sampling to each cell and supervising both local expression differences and tile-level expression patterns.
\section{Method}
\label{sec:method}

\subsection{Problem Setting and Method Overview}
\label{sec:problem_overview}

Given an H\&E image tile $I_t\in\mathbb{R}^{224\times224\times3}$ containing $N_t$ cells, we denote the center of cell $i$ by its tile-local pixel coordinate $\mathbf{x}_i\in\mathbb{R}^{2}$. The task is to predict a nonnegative gene expression profile for each cell from the H\&E tile and cell~coordinates.

Let $\mathcal{G}$ denote the union of genes measured across all samples, with $G=|\mathcal{G}|$. Each cell has an expression target $\mathbf{y}_i\in\mathbb{R}_{\geq0}^{G}$, whose observed entries contain normalized, log-transformed expression values. Since gene panels may differ across samples, we use a binary mask $\mathbf{A}_i\in\{0,1\}^{G}$ to indicate which genes are measured for cell $i$. This mask retains observed zeros and excludes unmeasured genes from expression supervision.
The predictor $f_\theta$ maps the tile and cell coordinates to raw gene expression predictions $\{\mathbf{z}_i\}_{i=1}^{N_t}=f_\theta\!\left(I_t,\{\mathbf{x}_i\}_{i=1}^{N_t}\right)$, with $\mathbf{z}_i\in\mathbb{R}^{G}$ for each cell $i$.

To effectively train the gene expression predictor $f_\theta$, the core components of our method include cell-level feature extraction from the tile-level feature map, and training losses based on relative and global expression profiles. As shown in Fig.~\ref{fig:overview}, CASAGE uses Cell-adaptive Spatial Aggregation (CSA) to capture each cell's morphology and surrounding tissue context. For the loss functions, Relative Expression Preservation (REP) helps resolve expression differences among cells within a tile, and Global Expression Supervision (GES) complements REP by distinguishing tile-level expression patterns with similar means.

\subsection{Cell-adaptive Spatial Aggregation}
\label{sec:readout}

Informative morphological cues may occur at different locations around each cell, depending on its shape and the surrounding tissue. A fixed neighborhood samples the same offsets for every cell and can miss these cues. CSA uses the feature at each cell center to predict sampling offsets and aggregation weights.

\subsubsection{Center feature extraction}
A pretrained Vision Transformer (ViT)~\cite{dosovitskiy2021vit} divides each H\&E tile into patches of width $p$ and produces a CLS token and a spatial feature grid $F_t\in\mathbb{R}^{M\times M\times D}$, where $M=224/p$ and $D$ is the token dimension. Each spatial token corresponds to a patch center. We map the tile-local pixel coordinate $\mathbf{x}_i$ of cell $i$ to a continuous token-grid coordinate $\mathbf{u}_i$ as follows:
\begin{equation}
\mathbf{u}_i=\phi(\mathbf{x}_i)
=\operatorname{clip}_{[0,M-1]}\!\left(
\frac{\mathbf{x}_i+0.5}{p}-0.5
\right)
\label{eq:grid_coordinates}
\end{equation}

Along each axis, patch $j$ covers pixel indices from $jp$ to $(j+1)p-1$, so its center $jp+(p-1)/2$ maps to grid index $j$. Coordinates outside the outermost patch centers are clipped to the grid boundaries.

We obtain the center feature at $\mathbf{x}_i$ by bilinear interpolation on the token grid:
\begin{equation}
\mathbf{q}_i=\operatorname{Bilinear}\!\left(F_t,\phi(\mathbf{x}_i)\right)
\in\mathbb{R}^{D}
\label{eq:grid_cell_feature}
\end{equation}
where bilinear interpolation combines the four neighboring token features with weights determined by the cell's relative position along the two grid axes.

\subsubsection{Adaptive sampling}
As shown in Fig.~\ref{fig:overview}(a), the Offset \& Weight Predictor $f_\omega$ is a two-layer MLP that takes the layer-normalized center feature as input:
\begin{equation}
\bigl\{(\mathbf{d}_{ik},a_{ik})\bigr\}_{k=1}^{4}
=f_\omega\!\left(\operatorname{LN}(\mathbf{q}_i)\right)
\label{eq:offset_weight_predictor}
\end{equation}
where $\operatorname{LN}$ denotes layer normalization, and each reference location $k$ has a displacement vector $\mathbf{d}_{ik}\in\mathbb{R}^{2}$ and an aggregation logit $a_{ik}\in\mathbb{R}$. The reference offsets are defined as
$\mathbf{b}_k\in\{(-r,0),(r,0),(0,-r),(0,r)\}$.
The reference distance $r$ is half the patch width of the default encoder. The final sampling positions are
\begin{equation}
\mathbf{p}_{ik}=\operatorname{clip}_{[0,223]}\!\left(
\mathbf{x}_i+\mathbf{b}_k+r\tanh(\mathbf{d}_{ik})
\right)
\label{eq:adaptive_positions}
\end{equation}

The displacement relative to each reference location is bounded by $r$ pixels along each axis, and clipping keeps the resulting point within the tile. The arrows in Fig.~\ref{fig:overview}(a) connect the center $\mathbf{x}_i$ to the resulting positions $\mathbf{p}_{ik}$. Applying the interpolation in Eq.~\eqref{eq:grid_cell_feature} at each sampling position $\mathbf{p}_{ik}$ gives $\mathbf{q}_{ik}=\operatorname{Bilinear}\!\left(F_t,\phi(\mathbf{p}_{ik})\right)$.

\subsubsection{Weighted aggregation and fusion}
The weighted sum combines the sampled features $\{\mathbf{q}_{ik}\}_{k=1}^{4}$ into the local context feature $\bar{\mathbf{q}}_i$, as shown in Fig.~\ref{fig:overview}(a). The aggregation weights $\alpha_{ik}$ are obtained by applying softmax to the logits $a_{ik}$.
\begin{equation}
\begin{aligned}
\alpha_{ik}
&=\frac{\exp(a_{ik})}{\sum_{j=1}^{4}\exp(a_{ij})}\\
\bar{\mathbf{q}}_i
&=\sum_{k=1}^{4}\alpha_{ik}\mathbf{q}_{ik}
\end{aligned}
\label{eq:adaptive_aggregation}
\end{equation}

Cell-level expression prediction can draw on both morphology at the cell center and cues from the surrounding tissue. 
We therefore use a learnable gate to combine the center feature $\mathbf{q}_i$ and the local context feature $\bar{\mathbf{q}}_i$:
\begin{equation}
\widetilde{\mathbf{q}}_i
=\mathbf{q}_i+\sigma(\gamma)(\bar{\mathbf{q}}_i-\mathbf{q}_i)
\label{eq:adaptive_fusion}
\end{equation}
where the trainable scalar $\gamma$ controls the fusion weight through the sigmoid function $\sigma$. As shown in Fig.~\ref{fig:overview}(a), the Gene Head $h_{\psi}$ is a two-layer MLP that maps the fused feature $\widetilde{\mathbf{q}}_i$ to the gene expression prediction $\mathbf{z}_i$ for cell $i$:
\begin{equation}
\mathbf{z}_i=h_{\psi}(\widetilde{\mathbf{q}}_i)\in\mathbb{R}^{G}
\label{eq:expression_prediction}
\end{equation}
where $\psi$ denotes the head parameters. The $g$-th entry of $\mathbf{z}_i$, denoted by $z_{ig}$, is the raw prediction for gene $g\in\{1,\ldots,G\}$.

Let $\mathcal{V}_{tg}$ denote the cells in tile $t$ with a measured value for gene $g$, where zero is a valid measurement. For a tile with measured targets, the cell-level regression loss is
\begin{equation}
L_{\mathrm{reg}}
=\frac{\sum_{g=1}^{G}\sum_{i\in\mathcal{V}_{tg}}\ell_{\mathrm{H}}(z_{ig},y_{ig})}
{\sum_{g=1}^{G}|\mathcal{V}_{tg}|}
\label{eq:reg_loss}
\end{equation}
where $\ell_{\mathrm{H}}$ denotes the Huber loss~\cite{huber1964robust} with threshold $1$, which limits the influence of large residuals for robust learning.

\subsection{Relative Expression Preservation Loss}
\label{sec:relative}

Cell-level regression supervises expression values for individual cells but does not explicitly constrain expression differences among cells within local tissue. To capture these differences, we introduce the Relative Expression Preservation (REP) loss. For each gene, REP compares predictions and measured targets after subtracting their respective tile means, as shown in the upper branch of Fig.~\ref{fig:overview}(b).

For each gene measured in cells in a tile, we compute the prediction and target means over the same measured cells.
\begin{equation}
\bar z_{tg}
=\frac{1}{|\mathcal{V}_{tg}|}
\sum_{i\in\mathcal{V}_{tg}}z_{ig};
\qquad
\bar y_{tg}
=\frac{1}{|\mathcal{V}_{tg}|}
\sum_{i\in\mathcal{V}_{tg}}y_{ig}
\label{eq:relative_means}
\end{equation}

Let $\mathcal{E}_t$ contain the measured cell--gene pairs in tile $t$. For a tile with eligible pairs, the REP loss on that tile is
\begin{equation}
L_{\mathrm{REP}}
=\frac{1}{|\mathcal{E}_t|}
\sum_{(i,g)\in\mathcal{E}_t}
\ell_{\mathrm{H}}\!\left(
z_{ig}-\bar z_{tg},
y_{ig}-\bar y_{tg}
\right)
\label{eq:rep_loss}
\end{equation}

Centering preserves the differences between cells and makes REP invariant to a common shift in predictions for the same tile and gene. For example, measured values $(1,5)$ and predictions $(2,4)$ yield centered values $(-2,2)$ and $(-1,1)$, respectively. REP penalizes the smaller predicted difference even though the two profiles have the same mean. Preserving the magnitude of these differences helps to distinguish cells with higher and lower expression of the same gene within a tissue region.

\subsection{Global Expression Supervision}
\label{sec:ges}

Tile-level supervision encourages the encoder to learn regional expression patterns from whole-tile morphology, complementing REP's focus on cell-to-cell differences. One approach uses the sum of cell expression for each gene as a target~\cite{gao2026cello}. The same sum can arise from strong expression in a few cells or weak expression in many. To distinguish these patterns, we introduce Global Expression Supervision (GES), which jointly supervises expression prevalence, mean positive expression, and the tile mean reconstructed from them.

To predict these tile-level statistics, we pass the encoder's CLS token through the CLS Head, a two-layer MLP with two output branches, as shown in Fig.~\ref{fig:overview}(c). For gene $g$ in tile $t$, $d_{tg}$ is the logit for the fraction of measured cells with positive expression, and $s_{tg}$ is the unconstrained output for the mean expression among those cells. We transform these outputs to obtain the prevalence $\hat p_{tg}$ and mean positive expression $\hat m_{tg}$, whose product reconstructs the tile mean $\hat\mu_{tg}$:
\begin{equation}
\hat p_{tg}=\sigma(d_{tg});\quad
\hat m_{tg}=\operatorname{softplus}(s_{tg});\quad
\hat\mu_{tg}=\hat p_{tg}\hat m_{tg}
\label{eq:ges_predictions}
\end{equation}

Let $\mathcal{C}=\{(t,g):|\mathcal{V}_{tg}|>0\}$ denote the tile--gene pairs with measured expression targets, and let $\mathcal{V}_{tg}^{+}=\{i\in\mathcal{V}_{tg}:y_{ig}>0\}$ denote the cells with positive expression. The subset $\mathcal{C}^{+}=\{(t,g)\in\mathcal{C}:|\mathcal{V}_{tg}^{+}|>0\}$ contains the pairs with at least one positive measurement. We compute the targets from normalized, log-transformed expression values:
\begin{equation}
p_{tg}=\frac{|\mathcal{V}_{tg}^{+}|}{|\mathcal{V}_{tg}|};
\quad
m_{tg}=\frac{\sum_{i\in\mathcal{V}_{tg}^{+}}y_{ig}}{|\mathcal{V}_{tg}^{+}|};
\quad
\mu_{tg}=\frac{\sum_{i\in\mathcal{V}_{tg}}y_{ig}}{|\mathcal{V}_{tg}|}
\label{eq:ges_targets}
\end{equation}
where $m_{tg}$ is defined only for pairs in $\mathcal{C}^{+}$. For these pairs, the tile mean satisfies $\mu_{tg}=p_{tg}m_{tg}$. A measured gene with zero expression in all cells contributes zero targets to the prevalence and tile-mean objectives but is excluded from the mean positive expression objective. The GES loss includes three terms that supervise $\hat{p}_{tg}$, $\hat{m}_{tg}$ and $\hat{\mu}_{tg}$, respectively:

\begin{equation}
\begin{aligned}
L_p
&=\frac{1}{|\mathcal{C}|}
\sum_{(t,g)\in\mathcal{C}}
\ell_{\mathrm{BCE}}(\hat p_{tg},p_{tg})
\end{aligned}
\end{equation}
\begin{equation}
\begin{aligned}
L_m
&=\frac{1}{|\mathcal{C}^{+}|}
\sum_{(t,g)\in\mathcal{C}^{+}}
\ell_{\mathrm{H}}(\hat m_{tg},m_{tg})
\end{aligned}
\end{equation}

\begin{equation}
\begin{aligned}
L_\mu
&=\frac{1}{|\mathcal{C}|}
\sum_{(t,g)\in\mathcal{C}}
\ell_{\mathrm{H}}(\hat\mu_{tg},\mu_{tg})
\end{aligned}
\end{equation}
\begin{equation}
\begin{aligned}
L_{\mathrm{GES}}
&=\frac{L_p+L_m+L_\mu}{3}
\end{aligned}
\label{eq:ges_loss}
\end{equation}
where the binary cross-entropy loss is used for the prevalence prediction and the Huber loss for the two expression means. %
The complete training loss is:
\begin{equation}
L=L_{\mathrm{reg}}+\alpha L_{\mathrm{REP}}
+\beta L_{\mathrm{GES}}
\label{eq:total_loss}
\end{equation}
where the weights $\alpha$ and $\beta$ control the contributions of REP and GES, respectively. Throughout training, $L_{\mathrm{reg}}$ and $L_{\mathrm{REP}}$ update the Gene Head $h_{\psi}$ and the trainable components of CSA (layer normalization, the Offset \& Weight Predictor $f_{\omega}$, and the fusion gate $\gamma$). $L_{\mathrm{GES}}$ updates the CLS Head, including both output branches. We initially freeze the visual encoder and then fine-tune all its parameters using gradients from all three losses.

As shown in Fig.~\ref{fig:overview}(d), CASAGE uses the H\&E tile and cell coordinates to predict all cell profiles in one forward pass through the encoder, CSA, and Gene Head. In the final prediction, the reported value $\hat y_{ig}=\max(0,z_{ig})$ clips the raw output at zero.
\section{Experiments}

\subsection{Experimental Setup}

\subsubsection{Dataset and preprocessing}
We evaluate CASAGE on 10X-Xenium-52, a benchmark introduced by CELLO~\cite{gao2026cello}. It comprises 52 H\&E WSIs paired with Xenium measurements from HEST-1k~\cite{jaume2024hest}. These WSIs span 12 organs and cover healthy, diseased, and cancerous tissues. It contains 520,402 image tiles of size $224\times224$ and 9,530,223 cells, with each tile associated with cell coordinates and gene expression measurements. The gene vocabulary size is $G=1915$. Cell-level counts are normalized to a maximum of 100 and then transformed using $\log(1+x)$. All training losses are computed only on genes measured in each sample, including observed zero expression.

We follow CELLO's data split~\cite{gao2026cello}. Table~\ref{tab:dataset-distribution} summarizes the benchmark splits and external cohort. \textit{Genes} counts measured genes in the vocabulary $\mathcal{G}$ defined in Sec.~\ref{sec:problem_overview}. For each WSI $s$, let $\mathcal{H}_s$ denote its top 200 highly variable genes selected from measured expression. \textit{HVG} reports $|\mathcal{H}_s\cap\mathcal{G}|$, the number of these genes in the vocabulary.

\begin{table}[!t]
\caption{Dataset distribution and gene coverage. Gene counts are reported as ranges across WSIs.}
\label{tab:dataset-distribution}
\centering
\small
\setlength{\tabcolsep}{3pt}
\begin{tabular}{@{}lrrrrr@{}}
\toprule
Split & Cells & Genes & WSIs & Tiles & HVG \\
\midrule
Training & 5,862,560 & 300--500 & 36 & 381,775 & 200 \\
Validation & 669,472 & 341--500 & 4 & 23,412 & 200 \\
Test & 2,998,191 & 341--500 & 12 & 115,215 & 200 \\
External & 818,935 & 292--901 & 4 & 40,445 & 40--161 \\
\bottomrule
\end{tabular}
\end{table}
The test set includes approximately three million cells from 12 tissue types. The six In-Distribution (ID) tissues are lung, breast, bowel, skin, pancreas, and lymphoid tissue. Four of the six Out-of-Distribution (OOD) tissues come from organs absent from training (brain, bone, heart, and ovary). For kidney and liver, the training set contains papillary renal cell carcinoma and healthy liver tissue, and the test set contains healthy kidney tissue and hepatocellular~carcinoma.

Following CELLO~\cite{gao2026cello}, we use four Xenium WSIs from HEST-1k~\cite{jaume2024hest} outside 10X-Xenium-52 for external evaluation. This cohort comprises 818,935 cells and differs from the benchmark in gene and HVG coverage (Table~\ref{tab:dataset-distribution}). The four WSIs come from three 10x Genomics data releases covering lung cancer, breast cancer, and skin melanoma, with both lung samples from the same release.

\subsubsection{Evaluation metrics}
For each test WSI, we compute the Pearson Correlation Coefficient (PCC) between predicted and measured expression across cells for each gene~\cite{fu2025ghist,gao2026cello}. Gene PCC is calculated by averaging valid gene-wise correlations. Genes with constant targets or fewer than ten valid cell pairs are excluded, while constant predictions for genes with variable targets are assigned a correlation of zero.

Following CELLO~\cite{gao2026cello}, we average the top $k$ gene-wise PCCs among all valid genes (MPG-$k$), the 200 most variable genes (HVG-$k$), or the 200 most spatially variable genes (SVG-$k$). For each WSI, HVGs and SVGs are selected from measured expression using Scanpy~\cite{wolf2018scanpy} and Moran's $I$ in Squidpy~\cite{palla2022squidpy}, respectively. The metrics are averaged across the testing WSIs for comparison. %
Different methods were compared %
using a paired spatial block bootstrap. Each replicate resamples $1{,}792\times1{,}792$-pixel blocks with replacement within each WSI. We recomputed PCCs from each model' fixed predictions on the same sampled cells and averaged the paired differences across WSIs, and two-sided $P$ values were calculated from the centered bootstrap distribution for statistical testing.

\subsubsection{Implementation details}
Virchow2~\cite{zimmermann2024virchow2} was used as the default visual encoder in our method. We set the reference sampling distance $r$ to 7 pixels, half of Virchow2's 14-pixel patch width, and used the same distance in image pixels across all backbones. We implemented CASAGE in PyTorch 2.9.0 and trained it for five epochs on two NVIDIA H200 GPUs using AdamW with a global batch size of 256. The visual encoder was frozen for the first three epochs and then fine-tuned with full parameters at learning rates of $7.5\times10^{-6}$ and $1.0\times10^{-5}$ in epochs four and five, respectively. The remaining trainable modules used an initial learning rate of $2\times10^{-4}$ with cosine decay. We applied weight decay of 0.01 to the encoder and 0.05 to the remaining modules, respectively, and used $\alpha=4$ for REP and $\beta=0.4$ for~GES based on the validation set.

\subsection{Comparison with State-of-the-Art Methods}

\begin{table*}[!tp]
\caption{Organ-wise comparison of single-cell gene expression prediction performance on 10X-Xenium-52. PCC scores are percentages. %
For statistical testing, $\ast$, $\ast\ast$, and $\ast\ast\ast$ denote Holm-adjusted $P<0.05$, $P<0.01$, and $P<0.001$ when compared with the best existing method (CELLO), respectively.}
\label{tab:comparison-organs}
\centering
\setlength{\tabcolsep}{3.5pt}
\setlength{\aboverulesep}{1pt}
\setlength{\belowrulesep}{1pt}
\renewcommand{\arraystretch}{0.95}
\small
\begin{tabular}{@{}llrrrr@{\hspace{8pt}}lrrrr@{\hspace{12pt}}}
\toprule
 & \multicolumn{5}{c}{In-Distribution (ID)} & \multicolumn{5}{c}{Out-of-Distribution (OOD)} \\
\cmidrule(lr){2-6}\cmidrule(lr){7-11}
Method & Organ & Gene PCC & HVG-10 & HVG-50 & HVG-200 & Organ & Gene PCC & HVG-10 & HVG-50 & HVG-200 \\
\midrule
UNet3+~\cite{huang2020unet3plus} & \multirow{9}{*}{Lung} & 8.08 & 48.97 & 28.93 & 10.81 & \multirow{9}{*}{Kidney} & 3.81 & 26.75 & 16.02 & 4.35 \\
DeepCell~\cite{nonchev2025deepspot} &  & 1.84 & 17.70 & 7.92 & 2.56 &  & 1.57 & 13.09 & 8.18 & 2.47 \\
sCellST~\cite{chadoutaud2026scellst} &  & 2.43 & 15.72 & 9.91 & 3.73 &  & 2.06 & 16.63 & 9.12 & 2.81 \\
DeepSpot2Cell~\cite{nonchev2025deepspot2cell} &  & 7.26 & 47.66 & 25.05 & 8.73 &  & 4.28 & 31.00 & 15.66 & 5.88 \\
GHIST~\cite{fu2025ghist} &  & 8.06 & 48.64 & 30.94 & 11.24 &  & 7.30 & 44.21 & 28.51 & 10.88 \\
SHEST~\cite{jeong2026shest} &  & 5.08 & 31.03 & 18.07 & 7.13 &  & 2.82 & 15.59 & 10.26 & 3.52 \\
Phoenix~\cite{tran2026phoenix} &  & 3.48 & 33.99 & 16.51 & 5.41 &  & 2.68 & 22.47 & 11.65 & 4.05 \\
CELLO~\cite{gao2026cello} &  & 11.07 & 55.37 & 38.27 & 14.92 &  & 9.54 & 56.25 & 34.68 & 13.69 \\
CASAGE &  & \textbf{12.25} & \textbf{55.51} & \textbf{39.58} & \textbf{16.33} &  & \textbf{11.42} & \textbf{58.66} & \textbf{37.05} & \textbf{15.45} \\
\midrule
UNet3+~\cite{huang2020unet3plus} & \multirow{9}{*}{Breast} & 7.98 & 46.88 & 21.30 & 5.48 & \multirow{9}{*}{Heart} & 2.09 & 22.27 & 11.49 & 3.55 \\
DeepCell~\cite{nonchev2025deepspot} &  & 12.79 & 54.28 & 34.79 & 13.07 &  & 0.55 & 9.06 & 4.39 & 0.76 \\
sCellST~\cite{chadoutaud2026scellst} &  & 8.23 & 38.62 & 25.25 & 9.90 &  & 0.80 & 11.61 & 5.84 & 1.50 \\
DeepSpot2Cell~\cite{nonchev2025deepspot2cell} &  & 16.22 & 61.85 & 40.66 & 16.58 &  & 3.96 & 27.89 & 16.86 & 7.14 \\
GHIST~\cite{fu2025ghist} &  & 18.53 & 64.90 & 48.92 & 22.07 &  & 2.93 & 24.54 & 14.31 & 4.85 \\
SHEST~\cite{jeong2026shest} &  & 10.51 & 43.79 & 30.68 & 12.92 &  & 1.47 & 18.24 & 8.88 & 2.61 \\
Phoenix~\cite{tran2026phoenix} &  & 9.96 & 44.34 & 29.95 & 11.94 &  & 1.26 & 12.79 & 6.06 & 2.07 \\
CELLO~\cite{gao2026cello} &  & 21.97 & 67.36 & 52.43 & 25.41 &  & 4.92 & \textbf{40.15} & 23.14 & 8.38 \\
CASAGE &  & \textbf{26.36} & \textbf{71.85} & \textbf{57.20} & \textbf{29.87} &  & \textbf{6.17} & 38.78 & \textbf{23.30} & \textbf{9.51} \\
\midrule
UNet3+~\cite{huang2020unet3plus} & \multirow{9}{*}{Bowel} & 5.88 & 36.49 & 23.18 & 8.97 & \multirow{9}{*}{Liver} & 5.24 & 41.41 & 29.12 & 9.75 \\
DeepCell~\cite{nonchev2025deepspot} &  & 5.35 & 26.54 & 17.21 & 6.03 &  & 6.11 & 42.24 & 28.99 & 10.33 \\
sCellST~\cite{chadoutaud2026scellst} &  & 5.19 & 21.03 & 15.77 & 6.30 &  & 3.24 & 27.27 & 16.54 & 5.65 \\
DeepSpot2Cell~\cite{nonchev2025deepspot2cell} &  & 9.61 & 53.81 & 32.24 & 11.69 &  & 4.05 & 36.69 & 22.37 & 5.20 \\
GHIST~\cite{fu2025ghist} &  & 14.42 & 64.50 & 45.28 & 18.01 &  & 6.64 & 42.55 & 31.84 & 11.20 \\
SHEST~\cite{jeong2026shest} &  & 6.54 & 26.14 & 18.77 & 7.84 &  & 4.17 & 33.12 & 22.91 & 7.90 \\
Phoenix~\cite{tran2026phoenix} &  & 7.82 & 54.63 & 30.09 & 10.80 &  & 2.64 & 22.43 & 13.70 & 4.62 \\
CELLO~\cite{gao2026cello} &  & 18.76 & 69.46 & 51.70 & 23.40 &  & 10.16 & 54.83 & 43.05 & 18.26 \\
CASAGE &  & \textbf{20.83} & \textbf{72.86} & \textbf{54.21} & \textbf{25.17} &  & \textbf{11.23} & \textbf{56.10} & \textbf{43.37} & \textbf{18.49} \\
\midrule
UNet3+~\cite{huang2020unet3plus} & \multirow{9}{*}{Skin} & 4.81 & 43.12 & 21.98 & 7.17 & \multirow{9}{*}{Bone} & 1.09 & 11.37 & 5.57 & 1.52 \\
DeepCell~\cite{nonchev2025deepspot} &  & 3.12 & 21.86 & 11.26 & 3.29 &  & 0.42 & 6.06 & 3.62 & 0.46 \\
sCellST~\cite{chadoutaud2026scellst} &  & 4.06 & 35.13 & 15.83 & 4.90 &  & 0.68 & 6.93 & 3.85 & 1.01 \\
DeepSpot2Cell~\cite{nonchev2025deepspot2cell} &  & 8.79 & 61.16 & 30.14 & 10.46 &  & 3.03 & 20.69 & 10.31 & 3.71 \\
GHIST~\cite{fu2025ghist} &  & 7.99 & 59.97 & 30.83 & 10.22 &  & 1.55 & 14.13 & 6.97 & 1.96 \\
SHEST~\cite{jeong2026shest} &  & 7.01 & 49.51 & 24.91 & 8.15 &  & -0.12 & 11.11 & 5.38 & 0.51 \\
Phoenix~\cite{tran2026phoenix} &  & 5.48 & 54.53 & 22.93 & 6.93 &  & 0.59 & 6.16 & 2.59 & 0.75 \\
CELLO~\cite{gao2026cello} &  & 10.94 & 67.65 & 38.79 & 13.58 &  & 2.20 & 18.97 & 9.60 & 2.82 \\
CASAGE &  & \textbf{12.90} & \textbf{70.96} & \textbf{41.44} & \textbf{15.47} &  & \textbf{4.27} & \textbf{24.18} & \textbf{13.32} & \textbf{5.23} \\
\midrule
UNet3+~\cite{huang2020unet3plus} & \multirow{9}{*}{Pancreas} & 2.26 & 24.95 & 13.48 & 4.41 & \multirow{9}{*}{Brain} & 1.88 & 24.88 & 11.26 & 3.49 \\
DeepCell~\cite{nonchev2025deepspot} &  & 2.54 & 23.83 & 14.24 & 4.68 &  & 1.48 & 12.42 & 7.37 & 2.26 \\
sCellST~\cite{chadoutaud2026scellst} &  & 2.79 & 18.80 & 13.32 & 5.27 &  & 1.00 & 10.50 & 6.44 & 1.93 \\
DeepSpot2Cell~\cite{nonchev2025deepspot2cell} &  & 6.17 & 38.10 & 25.38 & 9.96 &  & 2.42 & 35.89 & 16.49 & 4.28 \\
GHIST~\cite{fu2025ghist} &  & 5.39 & 32.58 & 23.67 & 9.68 &  & 2.22 & 39.92 & 16.53 & 4.39 \\
SHEST~\cite{jeong2026shest} &  & 3.55 & 27.91 & 20.01 & 8.29 &  & 2.11 & 22.87 & 12.42 & 3.70 \\
Phoenix~\cite{tran2026phoenix} &  & 2.70 & 19.26 & 12.11 & 4.71 &  & 1.19 & 23.61 & 7.85 & 2.24 \\
CELLO~\cite{gao2026cello} &  & 6.38 & \textbf{41.01} & \textbf{27.90} & 11.44 &  & 3.51 & 49.20 & 21.23 & 6.36 \\
CASAGE &  & \textbf{7.73} & 38.79 & 27.84 & \textbf{12.25} &  & \textbf{6.47} & \textbf{54.08} & \textbf{28.26} & \textbf{9.89} \\
\midrule
UNet3+~\cite{huang2020unet3plus} & \multirow{9}{*}{Lymphoid} & 3.36 & 31.94 & 14.45 & 3.98 & \multirow{9}{*}{Ovary} & 4.67 & 37.78 & 19.51 & 5.94 \\
DeepCell~\cite{nonchev2025deepspot} &  & 2.89 & 22.57 & 12.48 & 3.28 &  & 3.47 & 30.19 & 14.08 & 3.97 \\
sCellST~\cite{chadoutaud2026scellst} &  & 2.35 & 18.93 & 10.20 & 2.73 &  & 1.72 & 26.63 & 10.08 & 2.68 \\
DeepSpot2Cell~\cite{nonchev2025deepspot2cell} &  & 4.35 & 46.94 & 22.63 & 6.86 &  & 4.22 & 48.11 & 21.89 & 6.78 \\
GHIST~\cite{fu2025ghist} &  & 6.46 & 48.22 & 28.78 & 8.07 &  & 5.72 & 52.36 & 25.56 & 7.88 \\
SHEST~\cite{jeong2026shest} &  & 4.35 & 34.69 & 18.31 & 5.21 &  & 3.66 & 36.90 & 16.38 & 4.99 \\
Phoenix~\cite{tran2026phoenix} &  & 2.19 & 21.28 & 10.63 & 2.98 &  & 2.39 & 33.85 & 14.01 & 3.96 \\
CELLO~\cite{gao2026cello} &  & 7.44 & 48.48 & 30.19 & 8.99 &  & 6.11 & 52.19 & 27.60 & 8.76 \\
CASAGE &  & \textbf{11.28} & \textbf{62.17} & \textbf{41.41} & \textbf{13.28} &  & \textbf{8.81} & \textbf{57.92} & \textbf{32.01} & \textbf{10.83} \\
\midrule
UNet3+~\cite{huang2020unet3plus} & \multirow{9}{*}{Mean} & 5.40 & 38.73 & 20.55 & 6.80 & \multirow{9}{*}{Mean} & 3.13 & 27.41 & 15.50 & 4.77 \\
DeepCell~\cite{nonchev2025deepspot} &  & 4.76 & 27.80 & 16.32 & 5.48 &  & 2.27 & 18.85 & 11.10 & 3.37 \\
sCellST~\cite{chadoutaud2026scellst} &  & 4.17 & 24.71 & 15.05 & 5.47 &  & 1.58 & 16.59 & 8.65 & 2.60 \\
DeepSpot2Cell~\cite{nonchev2025deepspot2cell} &  & 8.73 & 51.58 & 29.35 & 10.71 &  & 3.66 & 33.38 & 17.26 & 5.50 \\
GHIST~\cite{fu2025ghist} &  & 10.14 & 53.13 & 34.73 & 13.22 &  & 4.39 & 36.29 & 20.62 & 6.86 \\
SHEST~\cite{jeong2026shest} &  & 6.17 & 35.51 & 21.79 & 8.26 &  & 2.35 & 22.97 & 12.70 & 3.87 \\
Phoenix~\cite{tran2026phoenix} &  & 5.27 & 38.01 & 20.37 & 7.13 &  & 1.79 & 20.22 & 9.31 & 2.95 \\
CELLO~\cite{gao2026cello} &  & 12.76 & 58.22 & 39.88 & 16.29 &  & 6.07 & 45.26 & 26.55 & 9.71 \\
CASAGE &  & \textbf{15.23}\pstars{\ast\ast} & \textbf{62.02}\pstars{\ast\ast} & \textbf{43.61}\pstars{\ast\ast} & \textbf{18.73}\pstars{\ast\ast} &  & \textbf{8.06}\pstars{\ast\ast} & \textbf{48.29}\pstars{\ast\ast} & \textbf{29.55}\pstars{\ast\ast} & \textbf{11.57}\pstars{\ast\ast} \\
\bottomrule
\end{tabular}
\end{table*}

We compare CASAGE with eight baselines grouped by visual encoder. Among conventional deep learning methods, UNet3+~\cite{huang2020unet3plus} uses cell masks to obtain cell features, DeepCell~\cite{nonchev2025deepspot} uses Inception features and incorporates neighboring-cell context, and sCellST~\cite{chadoutaud2026scellst} uses ResNet-50 with aggregate expression supervision.
Among the foundation model-based methods, DeepSpot2Cell~\cite{nonchev2025deepspot2cell} uses Phikon-v2 to encode cell-centered crops. GHIST~\cite{fu2025ghist} and SHEST~\cite{jeong2026shest} use cell masks to extract features or define crops, Phoenix~\cite{tran2026phoenix} predicts expression through conditional flow matching, and CELLO~\cite{gao2026cello} queries spatial tokens at cell coordinates. Note that these methods originally used different backbones, and for a fair comparison, we evaluate these four methods with Virchow2, the same encoder as CASAGE.

Table~\ref{tab:comparison-organs} shows that CASAGE achieves the highest mean PCC on all four metrics for both ID and OOD tissues. Compared with CELLO, the strongest baseline, mean Gene PCC rises from 12.76\% to 15.23\% for ID tissues and from 6.07\% to 8.06\% for OOD tissues. CASAGE ranks first on Gene PCC in all 12 tissue types and on HVG-10, HVG-50, and HVG-200 in 10, 11, and 12 tissue types, respectively. In brain tissue, which was absent from training, Gene PCC rises from 3.51\% with CELLO to 6.47\% with CASAGE.

\begin{figure*}[!tp]
\centering
\includegraphics[width=\textwidth,height=0.83\textheight,keepaspectratio]{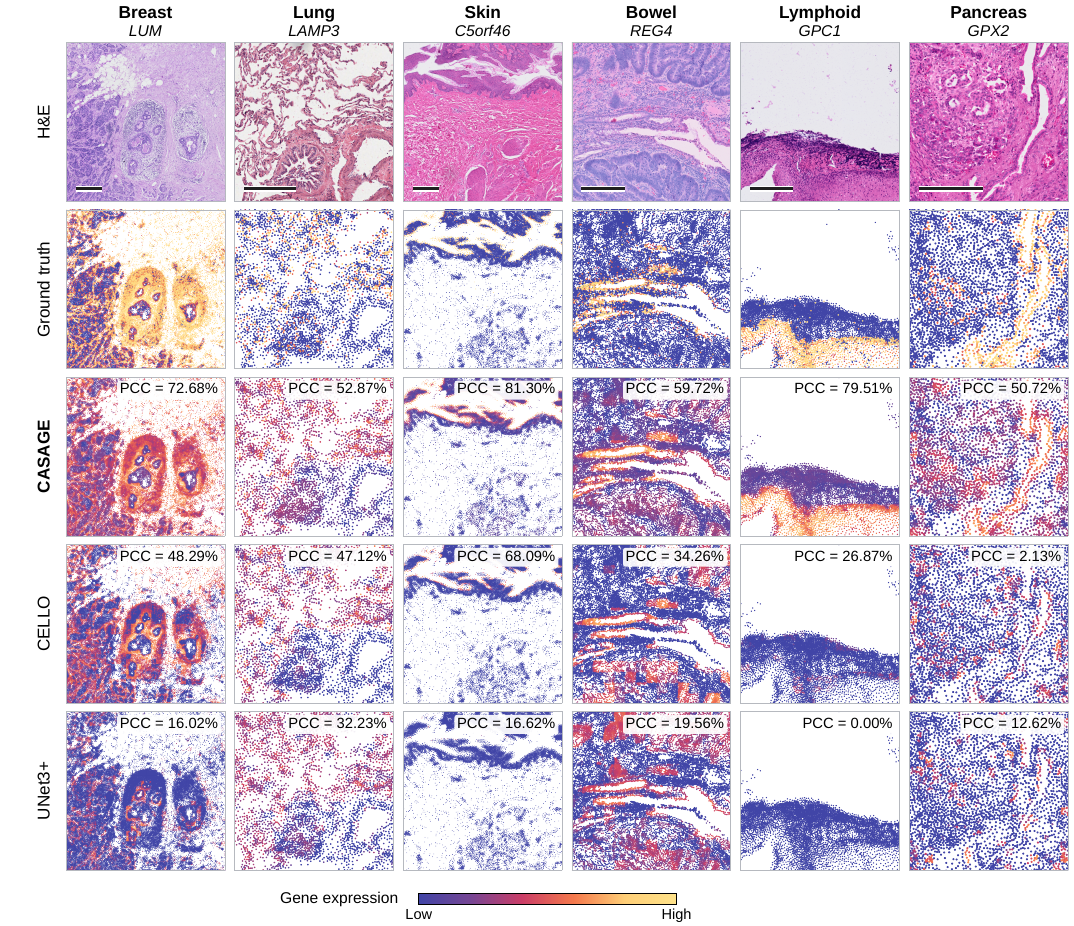}
\caption{Spatial gene expression in six ID tissues. Rows show H\&E, measured expression, and predictions from CASAGE, CELLO, and UNet3+. Each column shares a square-root color scale. PCC uses the displayed cells. Scale bars denote $250\,\mu$m.}
\label{fig:spatial-expression}
\par\vspace{12pt}
\begin{minipage}[t]{\columnwidth}
\vspace{0pt}
\captionof{table}{Component ablation on 10X-Xenium-52. Rows with CSA use measured-target masking. PCC scores are percentages.}
\label{tab:ablation}
\centering
\small
\setlength{\tabcolsep}{3pt}
\begin{tabular}{@{}ccc rrrr@{}}
\toprule
CSA & REP & GES & Gene PCC & HVG-10 & HVG-50 & HVG-200 \\
\midrule
\multicolumn{7}{c}{\textit{In-distribution}} \\
$\times$ & $\times$ & $\times$ & 12.72 & 56.55 & 38.39 & 15.72 \\
$\checkmark$ & $\times$ & $\times$ & 14.95 & 61.22 & 42.82 & 18.36 \\
$\checkmark$ & $\checkmark$ & $\times$ & 14.98 & 61.59 & 43.07 & 18.33 \\
$\checkmark$ & $\checkmark$ & $\checkmark$ & \textbf{15.23} & \textbf{62.02} & \textbf{43.61} & \textbf{18.73} \\
\midrule
\multicolumn{7}{c}{\textit{Out-of-distribution}} \\
$\times$ & $\times$ & $\times$ & 6.57 & 45.39 & 26.60 & 9.83 \\
$\checkmark$ & $\times$ & $\times$ & 7.78 & 47.51 & 28.79 & 11.08 \\
$\checkmark$ & $\checkmark$ & $\times$ & \textbf{8.06} & 48.16 & 29.48 & 11.53 \\
$\checkmark$ & $\checkmark$ & $\checkmark$ & \textbf{8.06} & \textbf{48.29} & \textbf{29.55} & \textbf{11.57} \\
\bottomrule
\end{tabular}
\end{minipage}\hfill
\begin{minipage}[t]{\columnwidth}
\vspace{0pt}
\centering
\includegraphics[width=0.8\columnwidth,trim=0 5bp 0 2.5bp,clip]{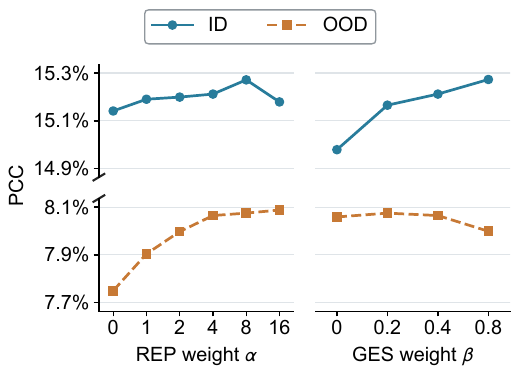}
\caption{Mean Gene PCC for ID (solid) and OOD (dashed) tissues as $\alpha$ varies at $\beta=0.4$ (left) and $\beta$ varies at $\alpha=4$ (right).}
\label{fig:weight-sensitivity}
\end{minipage}
\end{figure*}

Fig.~\ref{fig:spatial-expression} shows spatial expression maps in six ID tissues. In bowel tissue, CASAGE recovers narrow bands of elevated \textit{REG4} expression, reaching a PCC of 59.72\% compared with 34.26\% for CELLO. In lymphoid tissue, CASAGE recovers the boundary of an elevated \textit{GPC1} region, with a PCC of 79.51\% compared with 26.87\% for CELLO. CASAGE also reproduces regional \textit{LUM} contrast in breast tissue and the layered \textit{C5orf46} pattern in skin. It achieves the highest PCC for \textit{LAMP3} in lung at 52.87\%. In pancreas, it traces a curved band of elevated \textit{GPX2} expression with a PCC of~50.72\%. These examples show that CASAGE captures spatial expression patterns despite differences in intensity.

\subsection{Ablation Study}

\subsubsection{Component ablation}
Table~\ref{tab:ablation} evaluates the effectiveness of our proposed modules. Starting from bilinear grid sampling with regression over the full gene vocabulary, we progressively introduce CSA, REP, and GES. Adding CSA with measured-target masking improves Gene PCC by 2.23 and 1.21 percentage points for ID and OOD tissues, respectively. For OOD tissues, adding REP improves all four metrics, with the largest gain of 0.69 percentage points in HVG-50 PCC. For ID tissues, adding REP increases HVG-10 PCC by 0.37 percentage points, and adding GES raises HVG-50 PCC by 0.54 percentage points. These results suggest that cell-specific morphology provides a stronger basis for expression prediction when paired with supervision that captures cell-to-cell variation and tile-wide expression patterns.

\subsubsection{Sensitivity to loss weights}
Fig.~\ref{fig:weight-sensitivity} shows mean Gene PCC for ID and OOD tissues as we vary the REP weight $\alpha$ and the GES weight $\beta$ one at a time. Increasing $\alpha$ improves Gene PCC for OOD tissues across the tested range, with smaller changes for ID tissues. As $\beta$ increases, Gene PCC rises for ID tissues and peaks at $\beta=0.2$ for OOD tissues before declining slightly. A stronger GES objective may favor training-tissue patterns of gene prevalence and intensity that transfer less well when cellular composition shifts. We use $\alpha=4$, which yields the highest validation Gene PCC, and $\beta=0.4$ to balance performance across tissue groups.
\par

\begin{figure*}[!t]
\centering
\includegraphics[width=0.85\textwidth,trim=0 4.5bp 0 0,clip]{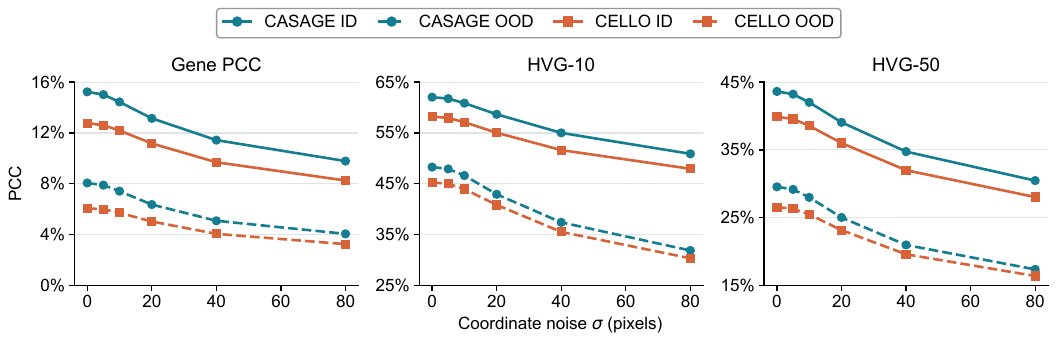}\par
\setlength{\abovecaptionskip}{2pt}
\caption{Performance of CASAGE and CELLO under Gaussian perturbations of cell coordinates. Solid and dashed curves show results for ID and OOD tissues, respectively. %
}
\label{fig:coordinate-robustness}
\end{figure*}

\begin{table}[!t]
\begingroup
\caption{Performance of single-cell gene expression prediction on external dataset. PCC scores are percentages. HVG-$k$ uses up to $k$ supported candidates.  $\ast$, $\ast\ast$, and $\ast\ast\ast$ denote Holm-adjusted $P<0.05$, $P<0.01$, and $P<0.001$ respectively when compared with the best existing method.}
\label{tab:external-results}
\centering
\footnotesize
\setlength{\tabcolsep}{2.45pt}
\begin{tabular}{@{}lrrrrr@{\hspace{12pt}}}
\toprule
Method & Gene PCC & HVG-10 & HVG-50 & HVG-200 & SVG-50 \\
\midrule
sCellST~\cite{chadoutaud2026scellst} & 2.38 & 14.10 & 6.17 & 3.10 & 11.95 \\
DeepSpot2Cell~\cite{nonchev2025deepspot2cell} & 5.01 & 35.88 & 15.70 & 7.46 & 28.81 \\
CELLO~\cite{gao2026cello} & 8.10 & 45.33 & 23.50 & 11.81 & 35.55 \\
CASAGE & \textbf{12.03}\pstars{\ast\ast} & \textbf{51.25}\pstars{\ast\ast} & \textbf{29.12}\pstars{\ast\ast} & \textbf{16.00}\pstars{\ast\ast} & \textbf{44.66}\pstars{\ast\ast} \\
\bottomrule
\end{tabular}
\par
\endgroup
\end{table}

\subsection{External Single-Cell Evaluation}
\label{sec:external-evaluation}

On the four external WSIs, we compared CASAGE with sCellST~\cite{chadoutaud2026scellst}, DeepSpot2Cell~\cite{nonchev2025deepspot2cell}, and CELLO without further fine-tuning. All methods were evaluated on the same cells and genes in each WSI.
As shown in Table~\ref{tab:external-results}, 
CASAGE achieved the highest mean PCC across all five metrics. Compared to CELLO, the best existing method, the mean Gene PCC improved from 8.10\% to 12.03\%, and HVG-50 increased from 23.50\% to 29.12\%. The Gene PCC gains over CELLO ranged from 2.96 to 4.81 percentage points across the four WSIs, showing that the improvement extends to the additional Xenium samples.

\subsection{Robustness to Cell Localization Errors}
\label{sec:coordinate-robustness}

Both CASAGE and CELLO use cell coordinates to extract image features. To assess how localization errors affect their predictions, we add isotropic Gaussian noise to the coordinates at inference:
\begin{equation}
\widetilde{\mathbf{x}}_i=\mathbf{x}_i+\boldsymbol{\epsilon}_i
\qquad
\boldsymbol{\epsilon}_i\sim\mathcal{N}(\mathbf{0},\sigma^2\mathbf{I}_2)
\label{eq:coordinate-noise}
\end{equation}

We evaluate $\sigma\in\{0,5,10,20,40,80\}$ pixels, with three independent perturbations at each nonzero $\sigma$ value. The mean area-equivalent diameter of the Xenium cell polygons is 38.5 pixels ($10.0\,\mu\mathrm{m}$) across the test set. Both models receive identical perturbations on all 12 test slides, with the images, expression targets, and cell assignments held fixed. We average the slide scores separately for ID and OOD tissues.

Fig.~\ref{fig:coordinate-robustness} shows that PCC declines for both methods as coordinate noise increases. CASAGE leads on all four metrics at every tested noise level for both ID and OOD tissues, with higher Gene PCC on each of the 12 slides. At $\sigma=80$ pixels, CASAGE achieves Gene PCC of 9.79\% for ID tissues and 4.06\% for OOD tissues, compared with 8.26\% and 3.25\% for CELLO. At the same noise level, a separate analysis on 3,000 fixed tiles yields mean tile-wise PCCs of 31.68\% for CASAGE and 24.98\% for CELLO. CASAGE maintains higher prediction accuracy than CELLO across the tested levels of cell localization error.
\section{Discussion}
\label{sec:discussion}

\begin{figure*}[!t]
\centering
\includegraphics[width=0.85\textwidth]{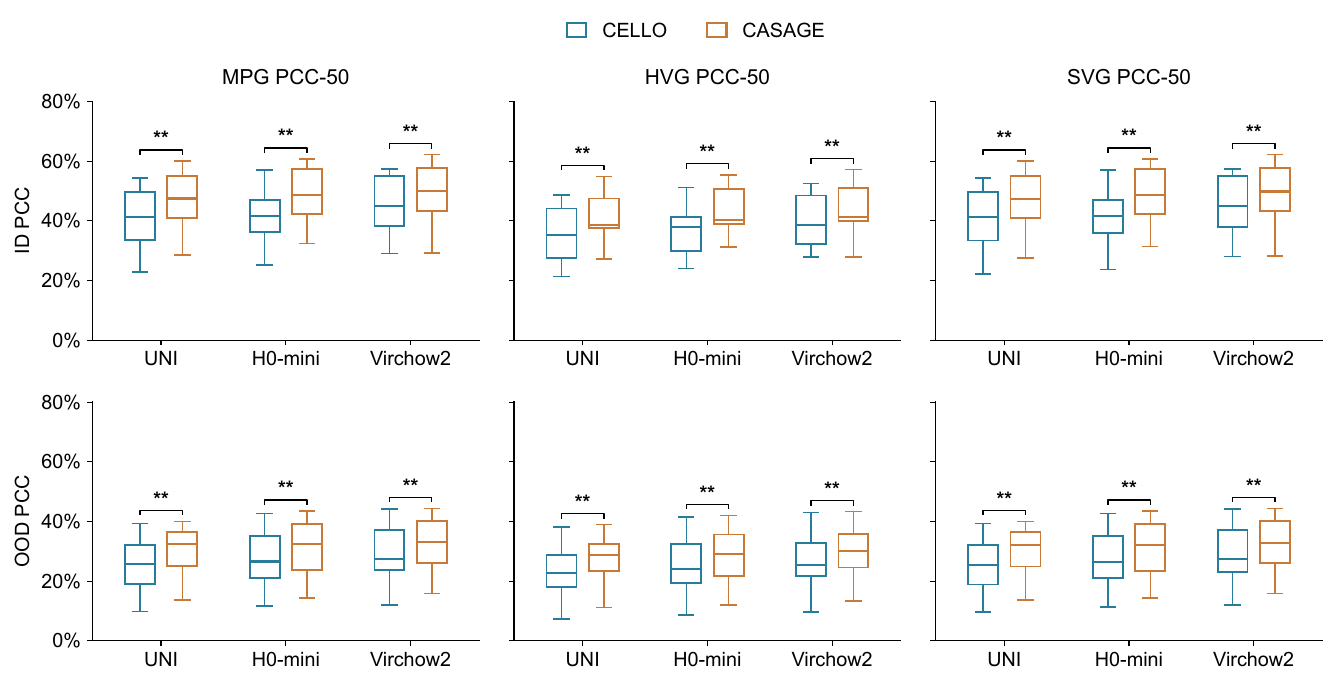}
\caption{Comparison between CASAGE and CELLO under different pre-trained visual encoders. Boxes show the median and interquartile range across six WSIs per split. Symbols $\ast$, $\ast\ast$, and $\ast\ast\ast$ denote Holm-adjusted $P<0.05$, $P<0.01$, and $P<0.001$, respectively.}
\label{fig:backbone}
\end{figure*}

As a pre-trained visual encoder is used in our method, we further evaluated the superiority of our method over existing methods under different visual encoders. As shown in  Fig.~\ref{fig:backbone}, when the visual encoder was set to UNI~\cite{chen2024uni}, H0-mini~\cite{filiot2025h0mini}, and Virchow2~\cite{zimmermann2024virchow2} respectively, 
CASAGE outperformed CELLO  across all the three metrics for both ID and OOD tissues. For ID tissues, HVG-50 PCC rose from 35.42\% to 41.21\% with UNI and from 36.75\% to 43.33\% with H0-mini. Virchow2 yielded the highest mean scores for CASAGE in both tissue groups, suggesting the generalizability of our method under different visual encoders.

The two loss functions REP and GES are plug-and-play modules in our method, and they can be applied to different  gene expression prediction backbones. To demonstrate this, we applied REP and GES to CELLO~\cite{gao2026cello} while retaining its distance-decay cross-attention.  
As shown in Table~\ref{tab:architecture-objective}, REP improved all four metrics, increasing Gene PCC from 12.76\% to 14.67\% for ID tissues and from 6.07\% to 7.47\% for OOD tissues. Adding GES further increased HVG-50 PCC by 1.29 and 0.81 percentage points, respectively, showing the general effectiveness of our loss functions on different backbones. 

In addition to the superior performance compared to the existing methods, our  CASAGE framework  also excels in computational efficiency. As shown in Table~\ref{tab:inference-time}, the WSI-level inference time of our method is 2.97s, which outperforms CELLO (3.02s) and is much more efficient than UNet3+~\cite{huang2020unet3plus} and DeepCell~\cite{nonchev2025deepspot}. The training time of our method is only 65.64\%, 31.20\% and 21.28\% that of CELLO, DeepCell and UNet3+, respectively.

Some limitations should be acknowledged in this study. First, due to the high gene expression measurement cost and limited public available H\&E datasets with single-gene expression measurements in the community, our model was only trained on 36 WSIs with 5.86 million measured cells. However, the experiments validated the model on both ID and OOD tissue types from 12 organ categories, and the validation on the external dataset further showed the effectiveness and generalization of our method. Second, although our method improved the single-cell gene expression prediction performance over the existing methods in terms of gene PCC, but the usefulness of the predicted expression in disease diagnosis and outcome prediction has not been validated. Future works could include increasing the training data scale and organ diversity, and validating its utility on downstream prediction tasks. %

\begin{table}[!t]
\caption{Applicability of REP and GES to CELLO. All PCC scores are expressed as percentages.}
\label{tab:architecture-objective}
\centering
\small
\setlength{\tabcolsep}{1.85pt}
\begin{tabular}{@{}lrrrr@{}}
\toprule
Method & Gene PCC & HVG-10 & HVG-50 & HVG-200 \\
\midrule
\multicolumn{5}{c}{\textit{In-distribution}} \\
CELLO~\cite{gao2026cello} & 12.76 & 58.22 & 39.88 & 16.29 \\
CELLO~\cite{gao2026cello} + REP & 14.67 & 60.44 & 42.52 & 18.01 \\
CELLO~\cite{gao2026cello} + REP + GES & \textbf{15.30} & \textbf{61.37} & \textbf{43.81} & \textbf{18.86} \\
\midrule
\multicolumn{5}{c}{\textit{Out-of-distribution}} \\
CELLO~\cite{gao2026cello} & 6.07 & 45.26 & 26.55 & 9.71 \\
CELLO~\cite{gao2026cello} + REP & 7.47 & 46.92 & 28.68 & 10.85 \\
CELLO~\cite{gao2026cello} + REP + GES & \textbf{8.08} & \textbf{47.79} & \textbf{29.49} & \textbf{11.43} \\
\bottomrule
\end{tabular}
\end{table}
\begin{table}[!t]
\caption{Gene PCC and runtime comparison between different methods.}
\label{tab:inference-time}
\centering
\small
\setlength{\tabcolsep}{3pt}
\begin{tabular}{@{}lrrrrr@{}}
\toprule
 & \multicolumn{2}{c}{Gene PCC (\%)} & \multicolumn{2}{c}{Inference time} & \\
\cmidrule(lr){2-3}\cmidrule(lr){4-5}
Method & ID & OOD & WSI (s) & Tile (ms) & Train (min) \\
\midrule
UNet3+~\cite{huang2020unet3plus} & 5.40 & 3.13 & 6.35 & 2.77 & 211 \\
DeepCell~\cite{nonchev2025deepspot} & 4.76 & 2.27 & 6.65 & 2.90 & 143.9 \\
CELLO~\cite{gao2026cello} & 12.76 & 6.07 & 3.02 & 1.32 & 68.4 \\
CASAGE & \textbf{15.23} & \textbf{8.06} & \textbf{2.97} & \textbf{1.30} & \textbf{44.9} \\
\bottomrule
\end{tabular}
\end{table}
\section{Conclusion}

In this paper, we presented CASAGE, a framework for predicting single-cell gene expression from H\&E-stained histological images. CASAGE combines Cell-adaptive Spatial Aggregation (CSA) with complementary expression supervision to better capture cell-specific morphological features and molecular heterogeneity. CSA learns where to sample and how to combine local features. Relative Expression Preservation (REP) preserves expression differences among cells within each tile, while Global Expression Supervision (GES) uses tile-level expression patterns to support single-cell prediction. Experiments on 12 held-out WSIs spanning 12 organs and approximately three million cells show that CASAGE outperforms the existing methods by a large margin, with relative gains in mean gene-wise Pearson correlation of 19.33\% in ID and 32.72\% in OOD tissues over the state-of-the-art CELLO model. These results suggest that CASAGE provides a useful approach for estimating cell-level molecular variation from routine histology. Future work will focus on multi-center training and validation with more tissue types, and exploring whether the predicted expression maps can guide targeted \mbox{molecular profiling}.
% Generated by IEEEtran.bst, version: 1.14 (2015/08/26)

\end{document}